\documentclass[letterpaper]{article} 
\usepackage{aaai2027}  
\usepackage[hyphens]{url}  
\usepackage{graphicx} 
\usepackage{natbib}  
\usepackage{caption} 
\usepackage{algorithm}
\usepackage{colortbl}
\usepackage{xcolor}
\usepackage{algorithm}
\usepackage{algpseudocode}
\usepackage{amsmath}
\usepackage{amssymb}
\usepackage{subcaption}

\definecolor{tablelightgreen}{HTML}{28a745}

\usepackage{newfloat}
\usepackage{listings}
\DeclareCaptionStyle{ruled}{labelfont=normalfont,labelsep=colon,strut=off} 
\floatstyle{ruled}
\newfloat{listing}{tb}{lst}{}
\floatname{listing}{Listing}

\usepackage{booktabs}

\title{SMVP: Multi-View Visual Token Pruning for Accelerating Vision-Language Spatial Understanding}
\author{
    Yunfeng Fan\textsuperscript{\rm 1},
    Zien Wang\textsuperscript{\rm 2},
    Jinqiang Cui\textsuperscript{\rm 1},
    Wenchao Xu\textsuperscript{\rm 2},
    Jiankun Yang\textsuperscript{\rm 1}\corresponding
}
\affiliations{
    \textsuperscript{\rm 1}Pengcheng Laboratory, Shenzhen, China\\
    \textsuperscript{\rm 2} Division of Integrative Systems and Design, The Hong Kong University of Science and Technology, Hong Kong, China\\
    \{fanyf, cuijq, yangjk\}@pcl.ac.cn, zwangpz@connect.ust.hk, wenchaoxu@ust.hk
}

\begin{document}

\maketitle

\begin{abstract}
Multimodal large language models (MLLMs) are increasingly employed for 3D spatial understanding from multi-view inputs, yielding a large number of visual tokens and substantial overhead. Existing visual token pruning methods are mainly designed for the single-view setting.
Transferring them directly to multi-view inputs exposes two challenges:
(i) \textit{the neglect of spatial-support tokens} that help the MLLM build spatial understanding through cross-view correspondence, and (ii) \textit{cross-view saliency redundancy}, where the same content kept across views wastes the token budget and limits the richness of information.
To address them, we propose Spatial Multi-View Pruning (\textbf{SMVP}), which prunes over the joint token pool of all views to preserve spatial-support tokens, termed anchors, while eliminating cross-view redundancy.
First, SMVP locates the anchors by scoring them with the strength of cross-view co-visibility and the distinctiveness of matches. It then retains globally salient and complementary tokens while suppressing content repeated across views, spending the limited budget on more informative content. Requiring no training, camera poses, or external geometry model, SMVP retains 98.4\% and 95.1\% of the full-token performance of two MLLMs on three benchmarks with only 10\% of the visual tokens, which requires only 13\% of the language-model FLOPs.
The code is available at \url{https://github.com/fanyunfeng-bit/SMVP}.
\end{abstract}


\section{Introduction}

Multimodal large language models (MLLMs) have achieved remarkable progress on 2D vision-language tasks such as image captioning and visual question answering \cite{liu2023llava, bai2023qwenvl, chen2024internvl}. Motivated by these advances, a growing body of work extends MLLMs from flat images to 3D spatial understanding, aiming to endow them with a human-like sense of space \cite{daxberger2025mm, huang20263drs}. 
Multi-view inputs, in which a scene is observed by several cameras or from multiple viewpoints, have become a natural and increasingly adopted setting for spatial reasoning \cite{yeh2025allangles, gholami2025ego3d}. By aggregating complementary evidence across views, MLLMs can reason about object layout, distance, and orientation, showing promising potential for scene understanding \cite{wang2026affordbot, chen2024pca, xu2026multi}.

\begin{figure}[t]
    \centering
    \includegraphics[width=0.9\columnwidth]
    {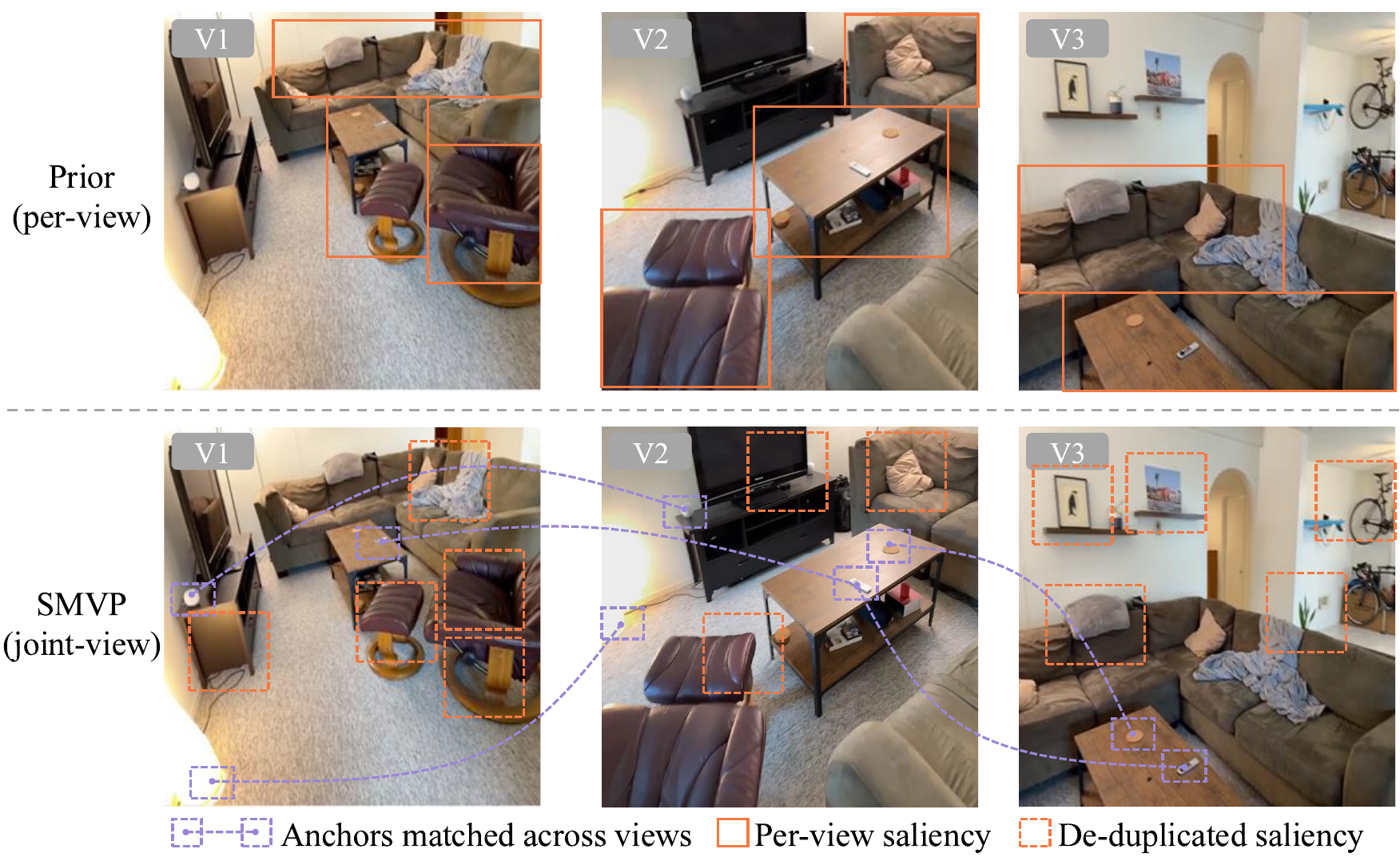}
    \vspace{-4pt}
    \caption{\textbf{The illustration of prior and our method.} Previous per-view pruning relies on within-view saliency, so cross-view overlap makes it over-concentrate on a few redundant objects while ignoring cross-view correspondence. In contrast, our SMVP mines cross-view anchors and compresses redundant tokens, better preserving spatial perception and more details.}
    \label{fig:comparison}
    \vspace{-6pt}
\end{figure}

However, the price of richer visual evidence is a rapidly growing number of visual tokens, which results in a substantial computational and memory burden \cite{alvar2025divprune, lin2025multi}. To relieve it, visual token pruning has been widely studied, and they usually rank tokens by two main criteria: 
(1) saliency, which reflects the importance of a token and favors prominent foreground content or query-relevant regions \cite{zhang2025vispruner, chen2024fastv, zhang2025sparsevlm}, 
and (2) diversity, which covers the scene as completely as possible to complement those already retained \cite{zhang2025cdpruner, bolya2023tome}. By jointly considering the two, these methods retain a compact yet representative subset of visual tokens.

\begin{figure*}[t]
  \centering
  \begin{subfigure}{0.32\textwidth}
    \includegraphics[width=\linewidth]{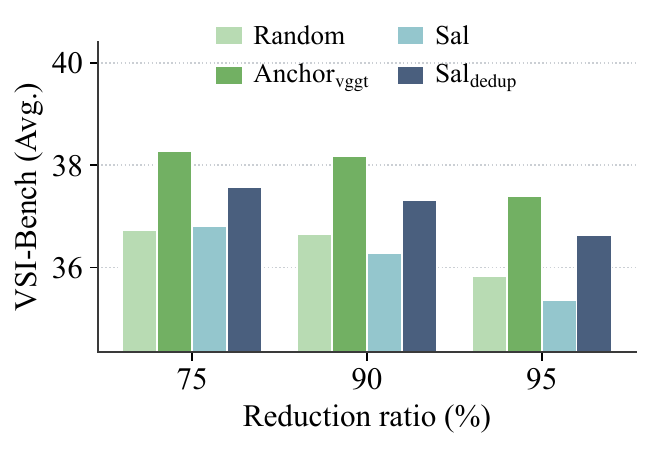}
    \caption{VSI-Bench (Avg.)}
    \label{fig:motiv_vsi}
  \end{subfigure}
  \hfill
  \begin{subfigure}{0.32\textwidth}
    \includegraphics[width=\linewidth]{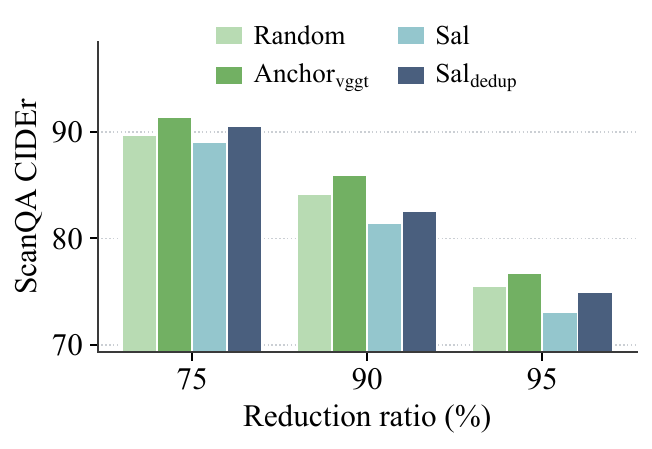}
    \caption{ScanQA (CIDEr)}
    \label{fig:motiv_cider}
  \end{subfigure}
  \hfill
  \begin{subfigure}{0.32\textwidth}
    \includegraphics[width=\linewidth]{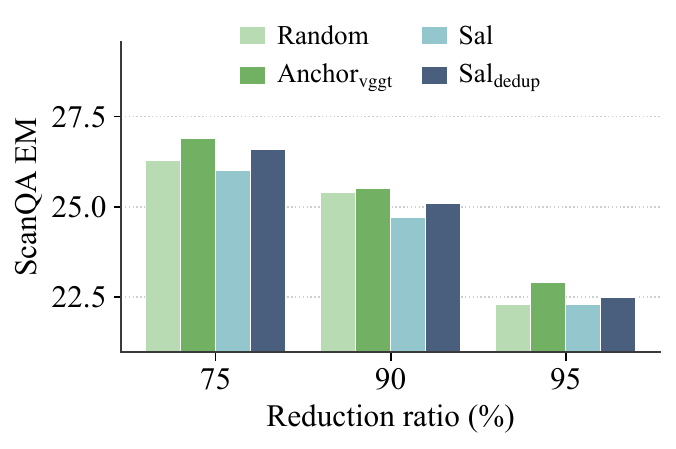}
    \caption{ScanQA (EM)}
    \label{fig:motiv_em}
  \end{subfigure}
  \vspace{-4pt}
  \caption{\textbf{Two properties overlooked by per-view pruning.} Under a fixed token budget on multi-view inputs using InternVL3-8B, two controlled comparisons are performed at three reduction ratios. Replacing 50\% of a random selection with high co-visibility anchors estimated by VGGT consistently improves performance, showing that cross-view \emph{spatial-support tokens} exist yet are missed by per-view selection. De-duplicating cross-view repeats within a saliency selection (Sal\,$\rightarrow$\,Sal$_{\mathrm{dedup}}$) also improves performance, showing that \emph{cross-view redundancy} wastes the budget and degrades spatial reasoning.}
  \label{fig:motivation}
  \vspace{-6pt}
\end{figure*}

However, these methods are fundamentally designed for the single-view setting, without modeling the relationships across views. 
Once applied to multi-view inputs, we find that their per-view criteria become blind to two properties on which 3D spatial reasoning critically depends, as shown in Fig.~\ref{fig:comparison}.
The first is the \textit{neglect of spatial-support tokens}. 
To characterize them, we begin by asking ``\textit{what allows an MLLM to recover 3D structure from several 2D images?}'', and hypothesize that the cross-view correspondences of the same 3D point serve as anchors, through which the model can relate the views and establish a shared spatial reference frame. 
To examine this hypothesis, we adopt VGGT \cite{vggt} to estimate the depth and camera pose of each view, back-project the visual tokens into a shared 3D space, where tokens that map to the same location across views are identified as cross-view correspondences. 
We designate tokens with high cross-view co-visibility as anchors and, under a fixed token budget, replace a fraction of the randomly kept tokens with them. As shown in Fig.~\ref{fig:motivation}, we can see that injecting anchors improves spatial reasoning over the random baseline across VSI-Bench and ScanQA at every reduction ratio, confirming that spatial-support tokens exist yet are overlooked by per-view pruning that ignores cross-view correspondence.
The second is \textit{cross-view redundancy}. Since adjacent views capture overlapping content, a per-view criterion selects each view's salient tokens independently and may repeatedly pick the same objects. To isolate this effect, we compare two saliency selections that differ only in whether cross-view repeats are allowed: a per-view variant that keeps each view's top-saliency tokens following~\cite{zhang2025vispruner}, and a de-duplicated variant that rejects a token already kept for the same 3D voxel. As Fig.~\ref{fig:motivation} shows, de-duplication consistently raises performance, establishing that cross-view redundancy not only wastes the budget but degrades spatial reasoning.

To fill this gap, we propose \textbf{Spatial Multi-View Pruning (SMVP)}, which prunes visual tokens over the joint pool of all views rather than compressing each view in isolation. SMVP preserves the spatial-support tokens that establish cross-view 3D correspondence while removing redundant saliency that merely recurs across overlapping views, so that the retained subset still represents the whole scene faithfully enough to answer diverse spatial queries.
Specifically, SMVP pursues these objectives through three complementary components.
The \emph{anchor} component preserves tokens whose cross-view recurrence is distinctive, ranking each token by the strength of its cross-view co-visibility and how unique those matches are. 
Conversely, the \emph{redundancy-aware saliency} component selects salient tokens while rejecting candidates that merely duplicate content already kept in other views, so that the salient tokens spread over distinct scene content with more details rather than a few copies. 
Finally, a lightweight \emph{coverage} component allocates the remaining budget to diverse regions and keeps the selection from collapsing onto limited local areas. Crucially, whereas our analysis relied on 3D geometry, SMVP approximates these cues from visual features alone, operating without training, camera poses, or any external geometry model. 

Our contributions are summarized as follows:
\begin{itemize}
    \item We identify two challenges that single-view token pruning faces on multi-view spatial reasoning, which are the neglect of cross-view spatial-support tokens (anchors), and the salient redundancy that overlapping views introduce.
    \item We propose SMVP, a plug-and-play method that operates over the joint multi-view token pool, preserving anchor tokens to assist MLLM's spatial understanding and suppressing salient cross-view duplication so that the token budget is not wasted on redundancy.
    \item Extensive experiments across several benchmarks and different MLLMs demonstrate that SMVP largely sustains spatial understanding even under aggressive pruning, and substantially improves inference efficiency.
\end{itemize}

\begin{figure*}[t]
    \centering
    \includegraphics[width=\textwidth]{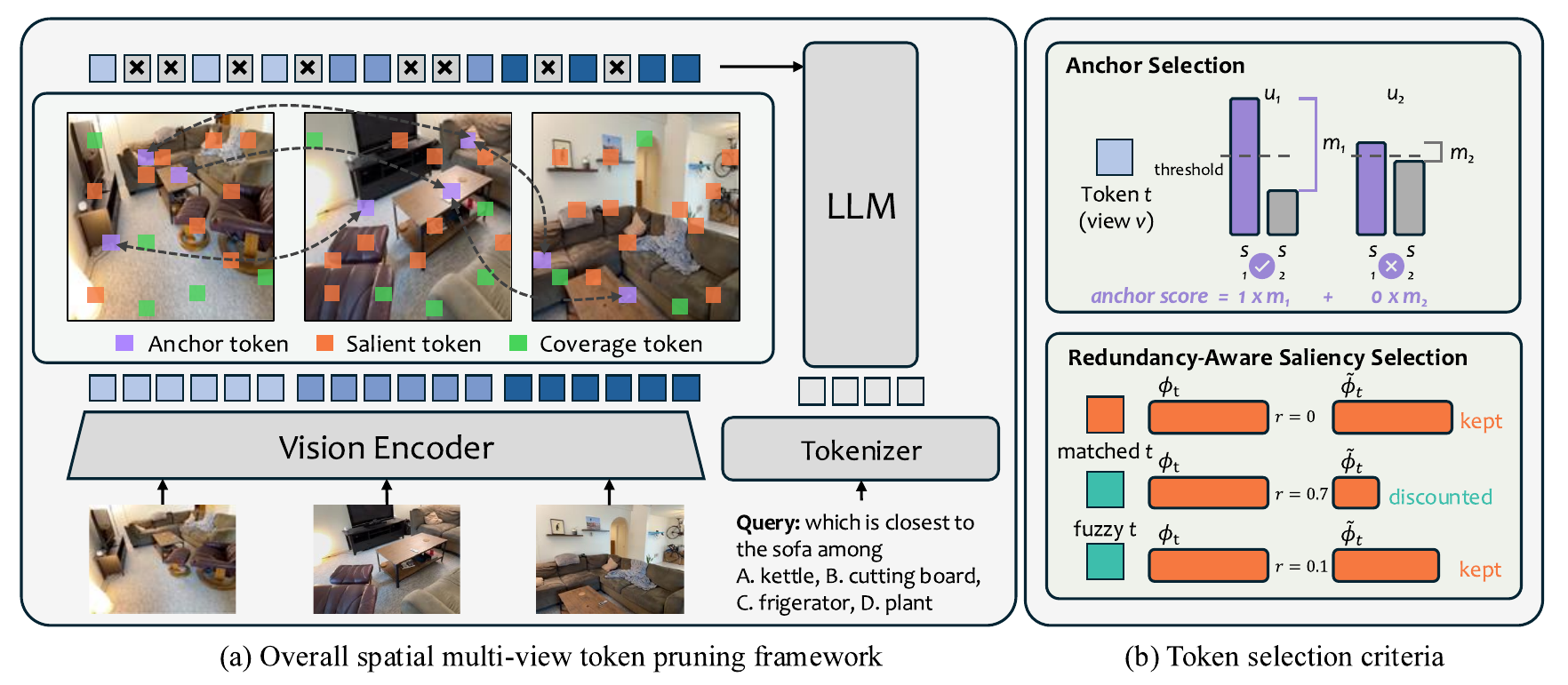}
    \vspace{-15pt}
    \caption{\textbf{Overview of SMVP.} (a) The multi-view inputs are encoded into a joint token pool, which SMVP prunes to a compact subset of three types: \emph{anchor} tokens that link the 3D structure across views, \emph{salient} tokens that preserve visually important objects, and \emph{coverage} tokens that keep the selection spread over the scene. 
    (b) anchor selection keeps tokens whose cross-view matches are confident and distinctive, while redundancy-aware saliency keeps salient tokens but discounts those that merely repeat content in other views. \textbf{SMVP operates based on features, requiring no training, camera poses, or external geometry.}}
    \label{fig:overall framework}
    \vspace{-10pt}
\end{figure*}

\section{Related Work}
\subsection{Visual Token Compression in MLLM}
MLLMs encode each image into a large number of visual tokens, making token pruning a common route for faster inference \cite{jin2025efficient, shao2025survey, zhang2026beyond}. Most training-free methods rank tokens by two criteria: saliency and diversity. Saliency-based approaches keep the most attended tokens, drawn from [CLS]-to-patch attention in the vision encoder \cite{zhang2025vispruner} or from text-to-visual and inter-layer attention in the language model \cite{chen2024fastv, zhang2025sparsevlm, xing2025pyramiddrop}. 
Diversity-based approaches instead select tokens that span as much visual content as possible, via a maximally diverse subset from determinantal point
processes \cite{zhang2025cdpruner} or by condensing tokens into representative ones \cite{bolya2023tome, shang2024prumerge}. Recent methods unify both criteria across the encoder and the language model \cite{visiontrim, zhang2025vscan, lin2025adaptvision}, and video methods further exploit temporal redundancy across frames \cite{shen2025fastvid, shao2025holitom}. Recent pruners also argue that spatial structure should survive pruning, keeping tokens at implicit RoPE coordinates \cite{sun2026ivc} or 2D-grid anchors \cite{huang2026n}; both define this structure within a single image. Despite their effectiveness, all these methods estimate saliency, diversity, or spatial structure within a single view and do not match tokens across views. Consequently, they can neither preserve cross-view spatial-support tokens nor eliminate the cross-view redundancy inherent to multi-view inputs, which is exactly the gap our work targets.

\subsection{Multi-View Spatial Reasoning of MLLM}
Extending MLLMs from 2D images to 3D spatial understanding has attracted growing interest \cite{huang2026mllm, wu2026spatial}. Recent benchmarks probe this ability from multi-view observations \cite{yang2025thinking, yeh2025allangles, gholami2025ego3d}, and several methods strengthen spatial reasoning through explicit cognitive maps or graph-based visual prompting \cite{yang2025thinking, gom}. Since multi-view inputs greatly enlarge the token sequence, a few compressors have been tailored to this setting. 
Geometry-guided methods back-project tokens into a shared 3D space and prune within and across voxels, yet they depend on camera poses and depth, which a general MLLM must obtain from an additional VGGT whose cost erodes the intended speedup \cite{li2026geo3dpruner} (quantified in our experiments). 
The methods designed for surround-view driving \cite{cao2026fastdrivevla} instead assign a separate token budget to each camera by feature diversity or text relevance \cite{xiong2026prune2drive, yang2026mvpruner}, but they treat views as independent pools without considering the cross-view content correlation. 
In contrast, our SMVP operates over the joint token pool of all views without training, camera poses, or any external geometry model, and thus explicitly exploits the content correlation between different views.

\section{Method}

\subsection{Overview}
\label{sec:method_overview}
A multi-view MLLM perceives a scene observed from $V$ views. The visual input is encoded into tokens $X^{v}\in \mathbb {R}^{V\times P\times C}$ by a vision encoder and a projector, where $P$ is the number of tokens per view and $C$ is the feature dimension. Together they form a joint pool of $M{=}VP$ tokens, and $\mathrm{view}(t)$ denotes the view index of token $t$. As the token count grows with the number of views, multi-view token pruning aims to retain only a fraction of the pool: given a keep ratio $r$, it keeps a budget of $K{=}V\cdot\mathrm{round}(rP)$ tokens, which are then passed to the language model.

As shown in Fig.~\ref{fig:overall framework}, our SMVP performs token pruning within the joint pool through three complementary components: (i) \emph{anchor selection}, which preserves the cross-view spatial-support tokens that carry 3D correspondence; (ii) \emph{redundancy-aware saliency selection}, which keeps salient content while discarding cross-view duplicates; and (iii) \emph{coverage}, which fills the residual budget to span the scene.
Unlike per-view pruners that compress each view in isolation, all three components operate over the joint pool and thus reason about relations across views.

\subsection{Cross-View Anchor Selection}
\label{sec:method_anchor}
The spatial-support tokens, which we term \emph{anchors}, are those that a scene re-exposes consistently and distinctively across views. We expect them to carry the correspondences through which the model relates views to a shared reference frame. 
To identify them without any camera pose or depth, we score each token by how reliably it is re-found in other views. Specifically, we measure token similarity by the cosine Gram matrix $G\in[-1,1]^{M\times M}$ with $G_{t,j}{=}\hat{x}_{t}^{\top}\hat{x}_{j}$, where $\hat{x}_t=x_t/\left| x_t \right|$ is the $\ell_2$-normalized feature of token $t$. 
For a token $t$ with $v{=}\mathrm{view}(t)$ and every other view $u\neq v$, we take the two largest similarities $s_1(t,u)\!\ge\!s_2(t,u)$ between $t$ and the tokens of $u$, and quantify the distinctiveness of the best match by its matching margin over the second best,
\begin{equation}
m(t,u)=\max\big(s_1(t,u)-s_2(t,u),\,0\big),
\label{eq:1}
\end{equation}
The match of $t$ in view $u$ is regarded as \emph{confident} when it is simultaneously strong and unique:
\begin{equation}
\mathbf{1}_{\mathrm{m}}(t,u)=\mathbf{1}\!\left[\,s_1(t,u)>\tau_a\ \wedge\ m(t,u)>m_a\,\right],
\label{eq:2}
\end{equation}
where $\tau_a$ and $m_a$ threshold the similarity and the margin. 
We then summarize the cross-view evidence of $t$ by its support and the total margin of its
confident matches,
\begin{equation}
\mathrm{sup}(t)=\!\sum_{u\neq v}\!\mathbf{1}_{\mathrm{m}}(t,u),
a(t)=\!\sum_{u\neq v}\!\mathbf{1}_{\mathrm{m}}(t,u)\,m(t,u),
\label{eq:3}
\end{equation}
where $\mathrm{sup}(t)$ counts how many views confidently re-identify $t$, and the anchor score $a(t)$ accumulates the margins of those confident matches. Thus $a(t)$ rewards both the \emph{quantity} of cross-view matches and their \emph{quality}: a token re-identified by more views through unique, high-margin correspondences forms a stable landmark, whereas repeated texture yields near-zero-margin matches that rarely pass the confidence test. We accordingly call a token \emph{matched} if $\mathrm{sup}(t)\!\ge\!1$ and \emph{fuzzy} otherwise.
Notably, Eq.~\ref{eq:3} is computed purely from visual features and requires no camera poses and depth.
Given the anchor score, we retain the $B_a{=}\mathrm{round}(\rho_a K)$ tokens with the highest $a(t)$; anchors are kept in every view where they occur, without de-duplication. 

\subsection{Cross-View Redundancy-Aware Saliency Selection}
\label{sec:method_salient}
Anchors secure the cross-view skeleton, but the model still needs the salient foreground content that a query concerns. We measure saliency by $\phi_t$, the [CLS]-to-patch attention of the vision encoder \cite{zhang2025vispruner} aggregated onto the token grid, and allocate $B_s{=}\mathrm{round}(\rho_s K)$ tokens to it. 
A naive top-$\phi$ selection, however, would retain many cross-view duplicates, since the same salient object recurs across overlapping views, spending this budget on the same object repeated and starve the rest of the scene.

We therefore select salient tokens so that the budget spreads over distinct content, rejecting candidates that duplicate what is already kept. As in the anchor score, a strong cross-view similarity is ambiguous, and the matching margin resolves it: for a \emph{fuzzy} token it is repeated texture and should be suppressed, whereas for a \emph{matched} token it reflects a distinctive landmark and should be spared. Concretely, we greedily add the token with the highest effective saliency,
\begin{equation}
\tilde{\phi}_t = \phi_t\,\mathbf{1}[\,r_t\le\tau_a\,],\
r_t = \mathbf{1}[\mathrm{sup}(t){=}0]\cdot\!\!\max_{\substack{j\in S\\ \mathrm{view}(j)\neq\mathrm{view}(t)}}\!\! G_{tj},
\label{eq:effsal}
\end{equation}
where $r_t$ is the largest similarity of $t$ to an already-kept token in another view; it is set to $0$ for \textit{matched} tokens and when $S$ holds no token from another view. A fuzzy candidate whose redundancy exceeds the same threshold $\tau_a$ that defines a confident match is thus rejected as a repeat of kept content, while a distinctive correspondence is never rejected.
We update $r_t$ after each pick and stop once $B_s$ tokens are added. This mirrors the anchor rule: a high-margin similarity is preserved as geometry, whereas a low-margin one is suppressed as redundancy.

Finally, a coverage component fills the residual budget so that the kept set spans the feature space rather than collapsing onto a few regions. Following the facility-location principle \cite{lin2011class}, starting from the current set $S$ we greedily add the token that most increases the coverage of the pool, measured by its summed similarity gains,
\begin{equation}
t^{\star}=\arg\max_{t\notin S}\ \sum_{p}\mathrm{relu}\!\big(G_{tp}-\mathrm{cov}_S(p)\big),
\label{eq:coverage}
\end{equation}
where $\mathrm{cov}_S(p)=\max_{j\in S}G_{jp}$ and update $\mathrm{cov}_S$ after each pick until $|S|{=}K$. In addition, every kept token marks its confident cross-view matches (Eq.~\ref{eq:2}) as fully covered ($\mathrm{cov}_S{=}1$), so that coverage does not spend budget on another view's copy of an already kept correspondence. The budget is split as $B_a{=}\mathrm{round}(\rho_a K)$ and $B_s{=}\mathrm{round}(\rho_s K)$, with the remaining $\rho_c K$ ($\rho_a{+}\rho_s{+}\rho_c{=}1$) assigned to coverage, which fills whatever budget remains so that exactly $K$ tokens are kept. The complete procedure is summarized in Algorithm~\ref{alg:smvp}. 

\noindent\textbf{Explanation.}
At first glance an anchor and a cross-view duplicate are indistinguishable, since both recur across views and similarity magnitude alone cannot separate them. What differs is \emph{what the recurrence encodes}. A duplicate is content-redundant and relationally inert, whose similarity is ambiguous, matching many tokens with a near-zero margin, so it singles out no particular point and only repeats an appearance already available from another view. 
An anchor is equally content-redundant but relationally load-bearing. Its match is unique (a large margin), so it is far more likely to identify the same 3D point in two views (as we verify with independent geometry below), linking their coordinate frames, which a single copy cannot do. The matching margin thus turns cross-view consistency into opposite decisions: a similarity that pins down a shared reference is a correspondence to keep in every view, whereas one that merely echoes appearance is a repetition to reduce to a single copy.

\begin{algorithm}[t]
\caption{Spatial Multi-View Pruning (SMVP)}
\label{alg:smvp}
\begin{algorithmic}[1]
\Require Gram matrix $G$, saliency $\phi$, view map $\mathrm{view}(\cdot)$, budget $K$,
thresholds $\tau_a,m_a$, ratios $\rho_a,\rho_s$
\Ensure kept token set $S$, $|S|{=}K$
\State compute $\mathrm{sup}(t)$ and $a(t)$ for all $t$ \Comment{Eq.~(1)--(3)}
\State $B_a\gets\mathrm{round}(\rho_a K)$,\quad $B_s\gets\mathrm{round}(\rho_s K)$
\State $S\gets\{\,B_a\text{ tokens with the largest }a(t)\,\}$ \Comment{anchor}
\For{$c=1$ \textbf{to} $B_s$} \Comment{redundancy-discounted saliency}
  \State $r_t\gets\mathbf{1}[\mathrm{sup}(t){=}0]\cdot\!\!\max\limits_{\substack{j\in S\\ \mathrm{view}(j)\neq\mathrm{view}(t)}}\!\! G_{tj}$ \ for all $t\notin S$
  \State $t^{\star}\gets\arg\max_{t\notin S}\ \phi_t\,\mathbf{1}[r_t\le\tau_a]$
  \State $S\gets S\cup\{t^{\star}\}$
\EndFor
\State $\mathrm{cov}(p)\gets\max_{j\in S}G_{jp}$ \ for all $p$ \Comment{coverage}
\State $\mathrm{cov}(p)\gets1$ for every confident match $p$ of a token in $S$
\While{$|S|<K$}
  \State $t^{\star}\gets\arg\max_{t\notin S}\ \sum_{p}\mathrm{relu}\big(G_{tp}-\mathrm{cov}(p)\big)$
  \State $S\gets S\cup\{t^{\star}\}$
  \State $\mathrm{cov}(p)\gets\max\big(\mathrm{cov}(p),G_{t^{\star}p}\big)$ \ for all $p$;\ $\mathrm{cov}\gets1$ on confident matches of $t^{\star}$
\EndWhile
\State \Return $S$
\end{algorithmic}
\end{algorithm}

\begin{table*}[t]
\centering
\footnotesize
\setlength{\tabcolsep}{6pt}
\renewcommand{\arraystretch}{1.}
\begin{tabular}{c | c c c c c c | c c | c | c}
\hline
\multicolumn{1}{c|}{}
& \multicolumn{6}{c|}{VSI-Bench}
& \multicolumn{2}{c|}{ScanQA}
& \multicolumn{1}{c|}{SQA3D}
& \multicolumn{1}{c}{} \\
\hline
Method & Rel. Dist & Route Plan & Rel. Dir & Abs. Dist & Room Size & Obj. Size
& CIDEr & EM & EM & Avg. \\
\hline
\rowcolor{gray!15}
\multicolumn{11}{c}{\textit{16 Frames, All 4096 Tokens} (100\%)} \\
\textcolor{gray}{Baseline}
& \textcolor{gray}{44.4} & \textcolor{gray}{27.8} & \textcolor{gray}{35.0}
& \textcolor{gray}{34.6} & \textcolor{gray}{41.4} & \textcolor{gray}{47.6}
& \textcolor{gray}{94.6} & \textcolor{gray}{27.8} & \textcolor{gray}{45.2}
& \textcolor{gray}{100.00\%} \\
\hline
\rowcolor{gray!15}
\multicolumn{11}{c}{\textit{16 Frames, Retained 1024 Tokens }\textcolor{tablelightgreen}{($\downarrow$75\%)}} \\
FastV
& 39.0 & 28.4 & 36.0 & 32.0 & 37.7 & 45.2
& 88.7 & 26.3 & 45.1 & 95.5\% \\
VisPruner
& \underline{43.2} & \underline{28.9} & \textbf{39.5} & \textbf{33.7}
& \underline{37.9} & \textbf{46.2} & \underline{89.6} & \underline{26.7} & \underline{45.5} & \underline{99.1\%} \\
MVPruner
& 42.5 & 28.6 & 36.2 & 29.1
& 37.5 & 43.6 & 88.2 & 26.5 & 44.9 & 95.1\% \\
\textbf{SMVP (Ours)}
& \textbf{44.9} & \textbf{29.4} & \underline{38.3} & \underline{32.8} & \textbf{38.5} & \underline{46.0} & \textbf{91.6} & \textbf{27.5} & \textbf{46.0} & \textbf{99.8\%} \\
\hline
\rowcolor{gray!15}
\multicolumn{11}{c}{\textit{16 Frames, Retained 416 Tokens }\textcolor{tablelightgreen}{($\downarrow$90\%)}} \\
FastV
& 35.8 & 29.4 & 35.1 & 30.5 & \underline{38.0} & 44.0
& 78.7 & 23.2 & 41.8 & 90.9\% \\
VisPruner
& 38.2 & 29.9 & \textbf{42.5} & \underline{30.5} & 37.8 & \underline{45.1}
& \underline{80.5} & \underline{24.3} & 41.9 & \underline{94.9\%} \\
MVPruner
& \underline{41.3} & \underline{30.4} & 37.6 & 27.3
& 35.1 & 39.8 & 76.4 & 22.7 & \underline{43.1} & 90.5\% \\
\textbf{SMVP (Ours)}
& \textbf{42.1} & \textbf{31.4} & \underline{39.3} & \textbf{32.3} & \textbf{39.4} & \textbf{46.4} & \textbf{84.1} & \textbf{25.5} & \textbf{44.8} & \textbf{98.4\%} \\
\hline
\rowcolor{gray!15}
\multicolumn{11}{c}{\textit{16 Frames, Retained 208 Tokens }\textcolor{tablelightgreen}{($\downarrow$95\%)}} \\
FastV
& 34.6 & 29.9 & 39.8 & 29.6 & \underline{37.4} & 42.9
& \underline{69.7} & \underline{20.2} & 38.8 & 88.6\% \\
VisPruner
& 33.1 & 30.5 & \textbf{42.1} & \underline{30.2} & 37.1 & \underline{43.3}
& 67.4 & 19.9 & 39.8 & \underline{89.3\%} \\
MVPruner
& \underline{38.3} & \textbf{31.4} & 38.5 & 26.4
& 31.4 & 36.7 & 65.3 & 19.8 & \underline{40.0} & 85.2\% \\
\textbf{SMVP (Ours)}
& \textbf{39.8} & \underline{30.9} & \underline{40.4} & \textbf{30.4} & \textbf{38.9} & \textbf{45.4}
& \textbf{77.2} & \textbf{23.5} & \textbf{42.7} & \textbf{94.9\%} \\
\hline
\end{tabular}%
\caption{\textbf{Performance comparison using InternVL3-8B with 16-view inputs.}
\textit{Avg.} is the mean, over the nine metrics of the three benchmarks, of each metric's score relative to the full-token baseline. The best and second-best are shown in \textbf{bold} and \underline{underlined}, respectively. SMVP achieves the best overall performance under different budgets.}
\label{tab:main_results}
\vspace{-4pt}
\end{table*}

\begin{table*}[t]
\centering
\footnotesize
\setlength{\tabcolsep}{6pt}
\renewcommand{\arraystretch}{1.}
\begin{tabular}{c | c c c c c c | c c | c | c}
\hline
\multicolumn{1}{c|}{}
& \multicolumn{6}{c|}{VSI-Bench}
& \multicolumn{2}{c|}{ScanQA}
& \multicolumn{1}{c|}{SQA3D}
& \multicolumn{1}{c}{} \\
\hline
Method & Rel. Dist & Route Plan & Rel. Dir & Abs. Dist & Room Size & Obj. Size
& CIDEr & EM & EM & Avg. \\
\hline
\rowcolor{gray!15}
\multicolumn{11}{c}{\textit{16 Frames, All 4096 Tokens} (100\%)}  \\
\textcolor{gray}{Baseline}
& \textcolor{gray}{44.9} & \textcolor{gray}{29.9} & \textcolor{gray}{37.6}
& \textcolor{gray}{21.9} & \textcolor{gray}{41.0} & \textcolor{gray}{45.1}
& \textcolor{gray}{68.9} & \textcolor{gray}{24.0} & \textcolor{gray}{41.2}
& \textcolor{gray}{100.00\%} \\
\hline
\rowcolor{gray!15}
\multicolumn{11}{c}{\textit{16 Frames, Retained 1024 Tokens }\textcolor{tablelightgreen}{($\downarrow$75\%)}} \\
FastV
& 36.1 & 29.4 & 35.6 & 18.7 & 40.2 & 40.8 & 59.6 & 20.7 & 38.6 & 90.4\% \\
VisPruner
& 40.6 & 28.4 & 35.4 & 20.8 & 39.0 & \underline{42.8} & 65.4 & \textbf{23.1} & 39.1 & 94.5\% \\
MVPruner
& \textbf{43.2} & \underline{29.9} & \underline{36.0} & \underline{21.0}
& \underline{40.4} & 42.5 & \textbf{66.0} & 22.5 & \textbf{40.7} & \underline{96.5\%} \\
\textbf{SMVP (Ours)}
& \underline{42.8} & \textbf{30.4} & \textbf{36.8} & \textbf{21.8} & \textbf{41.3} & \textbf{43.6} & \underline{65.6} & \underline{22.9} & \underline{40.0} & \textbf{97.7\%} \\
\hline
\rowcolor{gray!15}
\multicolumn{11}{c}{\textit{16 Frames, Retained 416 Tokens }\textcolor{tablelightgreen}{($\downarrow$90\%)}} \\
FastV
& 34.2 & 28.7 & 35.8 & 19.0 & 37.8 & 38.3 & 44.1 & 15.9 & 33.0 & 82.4\% \\
VisPruner
& 38.0 & 30.2 & 36.0 & \textbf{22.4} & 37.3 & \underline{42.4} & \underline{59.5} & 20.9 & 37.5 & 92.6\% \\
MVPruner
& \underline{38.5} & \textbf{31.2} & \textbf{37.3} & 21.2
& \underline{38.2} & 42.0 & 59.3 & \underline{21.0} & \underline{38.2} & \underline{93.2\%} \\
\textbf{SMVP (Ours)}
& \textbf{39.4} & \underline{30.9} & \underline{36.9} & \underline{22.1} & \textbf{39.1} & \textbf{44.1} & \textbf{61.1} & \textbf{21.7} & \textbf{38.6} & \textbf{95.1\%} \\
\hline
\rowcolor{gray!15}
\multicolumn{11}{c}{\textit{16 Frames, Retained 208 Tokens }\textcolor{tablelightgreen}{($\downarrow$95\%)}} \\
FastV
& 32.5 & 28.4 & 34.7 & 20.0 & 29.3 & 36.6 & 40.5 & 14.7 & 31.3 & 77.7\% \\
VisPruner
& 35.9 & 29.6 & \underline{35.0} & \underline{21.9} & \underline{35.4} & \underline{43.3} & \underline{51.6} & \underline{18.8} & 35.4 & \underline{88.2\%} \\
MVPruner
& \underline{36.2} & \textbf{31.3} & 34.7 & 19.5
& 35.1 & 42.6 & 49.8 & 18.0 & \underline{36.1} & 86.8\% \\
\textbf{SMVP (Ours)}
& \textbf{37.3} & \underline{30.1} & \textbf{36.4} & \textbf{22.5} & \textbf{35.9} & \textbf{44.5} & \textbf{56.5} & \textbf{20.3} & \textbf{37.2} & \textbf{91.8\%} \\
\hline
\end{tabular}%

\caption{\textbf{Performance comparison using Qwen2.5-VL-7B with 16-view inputs.} Notation as in Table~\ref{tab:main_results}.}
\label{tab:qwen_main_results}
\vspace{-10pt}
\end{table*}

\subsection{Complexity and Efficiency}
\label{sec:method_complexity}
SMVP is training-free and pose-free, and uses no external geometry model. Building the Gram matrix costs $O(M^2C)$ time and $O(M^2)$ memory, and the anchor and saliency stages are light. The coverage greedy costs $O(K_cM^2)$ for its $K_c{=}\rho_cK$ picks if every gain is recomputed; we instead re-score after each pick only the tokens whose coverage changed, which yields exactly the same selection at a fraction of the time. At 16 views and a 10\% budget, the Gram matrix, anchor, saliency, and coverage stages take about 6, 1, 2, and 36\,ms, respectively. The anchor score needs only a top-2 search between each pair of views, and the redundancy check of the saliency stage keeps a running maximum similarity to the kept tokens instead of rescanning them. With InternVL3-8B (10\% budget, 256 tokens per view), selection takes 20/46/137/600\,ms at 8/16/32/64 views with 0.09/0.25/0.88/3.3\,GB of extra memory, while saving 0.4/0.8/1.7/3.8\,s of LLM prefill. The quadratic memory accommodates roughly 100 views with the 8B model on a 24\,GB GPU; beyond that, a top-$k$ sparse similarity would reduce it to $O(Mk)$. Furthermore, SMVP relies solely on encoder features rather than the language model's attention, so, unlike pruners that must materialize LLM attention maps, it keeps the pruned sequence compatible with efficient kernels such as FlashAttention \cite{dao2022flashattention}.

\section{Experiment}
\subsection{Experimental Settings}

\paragraph{Datasets and metrics.}
We evaluate on three 3D question-answering benchmarks: VSI-Bench~\cite{yang2025thinking}, ScanQA~\cite{scanqa} (validation split), and SQA3D~\cite{sqa3d} (test split). On VSI-Bench we report its spatial-reasoning tasks: relative distance, route planning, and relative direction, scored by accuracy, and absolute distance, room size, and object size, scored by Mean Relative Accuracy (MRA)~\cite{yang2025thinking}, which averages $\mathbf{1}(|\hat{y}-y|/|y|<1-\theta)$ over $\theta\in\{0.50,0.55,\ldots,0.95\}$. ScanQA reports CIDEr and exact match (EM), and SQA3D reports EM as in \cite{li2026geo3dpruner}. All methods are scored by the same script with the standard pycocoevalcap CIDEr, after lower-casing predictions and references and removing articles and punctuation. Each input consists of 16 frames uniformly sampled from the RGB observations.

\paragraph{Baselines.} We use two MLLMs, InternVL3-8B~\cite{chen2024internvl} and Qwen2.5-VL-7B~\cite{bai2023qwenvl}, and compare against the uncompressed model (Baseline), the single-view pruners FastV~\cite{chen2024fastv} and VisPruner~\cite{zhang2025vispruner}, and the multi-view pruner MVPruner~\cite{yang2026mvpruner}, all sharing the same inputs, prompts, and evaluation pipeline within each backbone.

\begin{figure}[t]
    \centering
    \includegraphics[width=0.8\columnwidth]
    {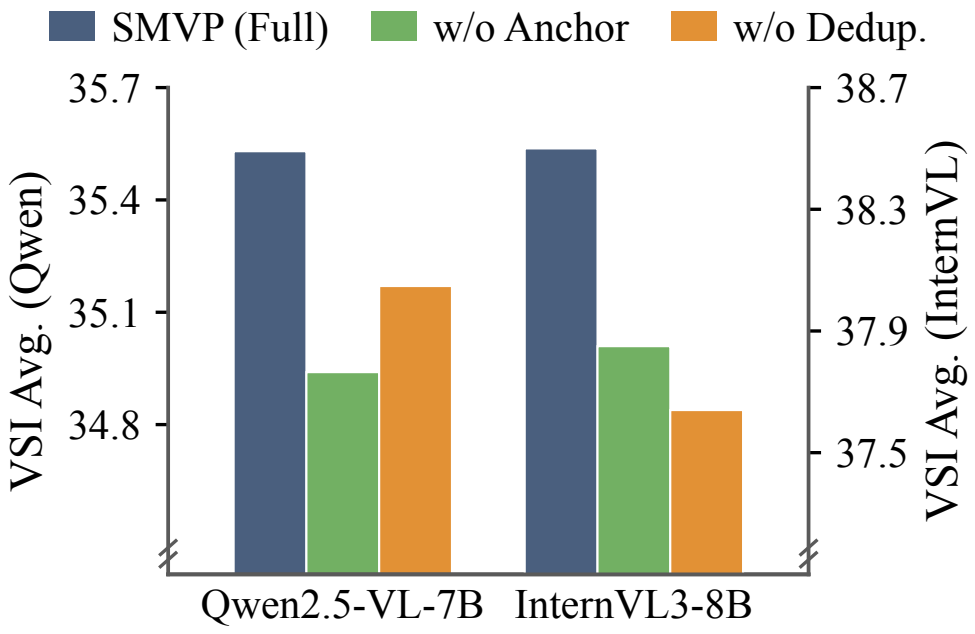}
    \vspace{-6pt}
    \caption{\textbf{Ablation study of SMVP on VSI-Bench} (10\% tokens). Left and right axes use different scales.}
    \label{fig:ablation}
    \vspace{-8pt}
\end{figure}

\begin{figure}[t]
  \centering
  \includegraphics[width=0.7\linewidth]{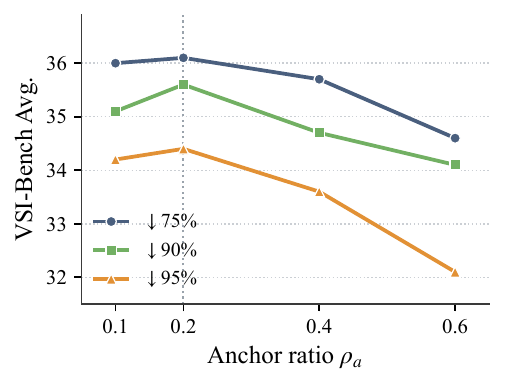}
  \vspace{-6pt}
  \caption{\textbf{Impact of the anchor ratio $\rho_a$.} VSI-Bench average of SMVP on Qwen2.5-VL-7B.}
  \label{fig:anchor_ratio}
  \vspace{-6pt}
\end{figure}

\paragraph{Implementation details.}
We set $\rho_a{=}0.2$, $\rho_s{=}\rho_c{=}0.4$, $\tau_a{=}0.85$, and $m_a{=}0.12$; these values were selected on VSI-Bench with Qwen2.5-VL-7B and then kept fixed for the other benchmarks, InternVL3-8B, and all budgets. FastV and VisPruner use their default settings, and MVPruner prunes at layers $L_1{=}0$ and $L_2{=}16$ as in its paper. All pruners keep 25\%, 10\%, or 5\% of the 4,096 visual tokens (1,024, 416, or 208 tokens). Kept tokens enter the LLM in their original view and raster order, each view keeping its image delimiters, and Qwen2.5-VL tokens keep their original M-RoPE positions. No per-view minimum is enforced, yet no view is emptied on VSI-Bench (0 of 4,608 views at every budget). Decoding is greedy; selection is deterministic. Accuracy is evaluated on RTX 4090 GPUs, and latency on a single RTX 3090.

\subsection{Main Results}

\paragraph{Comparison with other methods.}
As shown in Tables~\ref{tab:main_results} and~\ref{tab:qwen_main_results}, SMVP achieves the highest \textit{Avg.} at every budget on both backbones. With 25\% of the tokens, it even slightly exceeds the full-token model on VSI-Bench relative distance and route planning, reflecting the redundancy of multi-view input. It retains 99.8\%, 98.4\%, and 94.9\% of the full-token performance at 25\%, 10\%, and 5\% budgets on InternVL3-8B, and 97.7\%, 95.1\%, and 91.8\% on Qwen2.5-VL-7B. Its margin over the strongest competitor grows from 0.7 to 3.5 and 5.6 points on InternVL3-8B, and from 1.2 to 1.9 and 3.6 points on Qwen2.5-VL-7B, as the budget tightens. At 25\%, the budget is ample enough for most selectors to keep the useful tokens; the 10\% and 5\% budgets that make multi-view input affordable are where cross-view selection matters.

\subsection{Ablation Studies}

\paragraph{Impact of individual components.}
We ablate SMVP on VSI-Bench at a $10\%$ budget (Fig.~\ref{fig:ablation}). \emph{w/o Anchor} sets $\rho_a{=}0$ and gives its budget to coverage, so it also serves as an anchor-free joint-pool control with the same features and budget; \emph{w/o Dedup.} selects salient tokens by plain top-$\phi$. Removing either component lowers the average on both backbones, with the anchor mattering more on Qwen2.5-VL-7B and de-duplication more on InternVL3-8B, which suggests that the two are complementary.

\paragraph{Impact of the proportion of anchors.}
Varying $\rho_a$ with the remaining budget split equally between saliency and coverage (Fig.~\ref{fig:anchor_ratio}), accuracy peaks at $\rho_a{=}0.2$ at all three budgets: $\rho_a{=}0.1$ keeps too few anchors, while larger values starve the salient and coverage tokens, more severely at tighter budgets. Performance is also insensitive to the matching thresholds: with InternVL3-8B at a 10\% budget, varying $\tau_a\in[0.75,0.90]$ or $m_a\in[0.08,0.20]$ changes the VSI-Bench average by at most 0.3 points from the default.

\paragraph{Integration with query signal.}

\begin{table}[t]
  \centering
  \small
  \setlength{\tabcolsep}{5pt}
  {%
  \begin{tabular}{lcccc}
    \toprule
    & VSI-Bench
    & \multicolumn{2}{c}{ScanQA}
    & SQA3D \\
    \cmidrule(lr){2-2}
    \cmidrule(lr){3-4}
    \cmidrule(lr){5-5}
    Method
    & Avg.
    & CIDEr
    & EM
    & EM \\
    \midrule
    SMVP
    & 37.6 & 77.2 & 23.5 & 42.7 \\
    SMVP + Query-aware
    & \textbf{38.2}
    & \textbf{79.0}
    & \textbf{24.5}
    & \textbf{42.9} \\
    \midrule
    Gain
    & +0.6 & +1.8 & +1.0 & +0.2 \\
    \bottomrule
  \end{tabular}%
  }
  \vspace{-4pt}
  \caption{\textbf{Integration with query-aware selection} on InternVL3-8B (16 frames, 5\% final budget).}
  \label{tab:query_integration}
  \vspace{-6pt}
\end{table}

We append a query-aware pruning stage \cite{huang2026n} at the middle decoder layer of SMVP, keeping the backbone, hyperparameters, and layer-averaged token budget unchanged. As Table~\ref{tab:query_integration} shows, the query signal improves all three benchmarks (e.g., VSI-Bench $37.6\rightarrow38.2$ and ScanQA CIDEr $+1.8$), so the spatially structured token set of SMVP can be further refined with query-specific cues from the question.

\paragraph{Efficiency analysis.}
Tab.~\ref{tab:efficiency} times the full pipeline of InternVL3-8B on 200 VSI-Bench samples. At a 10\% budget, SMVP reduces LLM prefill FLOPs by $7.6\times$ ($26.5$T$\rightarrow$$3.5$T), TTFT by 62\% ($1197\rightarrow457$~ms), and total latency by 41\%, with only 48~ms of selection. It matches the cost of VisPruner and of MVPruner, which prunes inside the LLM, whereas FastV exceeds the full-model peak memory; pre-LLM pruning leaves the peak unchanged, as it is reached in the vision encoder. The saving grows with more views: at 64 views, encoding, selection, and prefill drop from 5.2\,s to 2.0\,s.

\begin{table}[t]
\centering
\small
\setlength{\tabcolsep}{3pt}
\begin{tabular}{lccccccc}
\hline
Method & FLOPs & Enc. & Sel. & Prefill & TTFT & Total & Mem \\
\midrule
\textcolor{gray}{Baseline} & \textcolor{gray}{26.5T} & \textcolor{gray}{210} & \textcolor{gray}{--}
 & \textcolor{gray}{985} & \textcolor{gray}{1197} & \textcolor{gray}{1906} & \textcolor{gray}{15.7} \\
\hline
FastV      & 5.2T & 211 & --   & 274 & 485 & 1161 & 20.0 \\
VisPruner  & 3.5T & 223 & 39   & 183 & 445 & 1119 & 16.0 \\
MVPruner   & 3.6T & 211 & --   & 231 & 442 & 1116 & 15.2 \\
\rowcolor{gray!12}
\textbf{SMVP} & 3.5T & 223 & 48 & 183 & 457 & 1130 & 16.0 \\
\hline
\end{tabular}
\vspace{-4pt}
\caption{\textbf{End-to-end efficiency on VSI-Bench with InternVL3-8B} at a $10\%$ budget (416 tokens). FLOPs are LLM prefill FLOPs; times are medians in ms; TTFT covers encoding, selection, and prefill; Total adds 32 decoded tokens; Mem is end-to-end peak memory in GB.}
\label{tab:efficiency}
\vspace{-4pt}
\end{table}

\paragraph{SMVP anchors are distinctive cross-view matches.}
Over the selected anchors on VSI-Bench with InternVL3-8B, we measure \textit{view spread}, the fraction of views holding at least one anchor, and \textit{pairing}, the fraction of anchors whose most similar token in another view is also selected (Table~\ref{tab:corr}). SMVP anchors span almost every view even at 5\%, and their partners are co-selected up to $93\times$ more often than for a random subset. As pairing uses SMVP's own features, we also check anchors against independent geometry: with 3D points reconstructed by VGGT-1B \cite{vggt} from the same frames, a confident anchor match into a view where the point is visible lands on the same point (within one token's 3D footprint) 48\% and 37\% of the time at the 25\% and 10\% budgets, versus 24\% for unfiltered nearest neighbours and 2.3\% for random pairs (and 11\% at 5\%, where weaker matches enter). Anchors are thus far more often true correspondences than chance or plain matching.

\begin{table}[t]
\centering
\small
\setlength{\tabcolsep}{9pt}
\begin{tabular}{lccccc}
\toprule
 & \multicolumn{2}{c}{View spread} & \multicolumn{3}{c}{Pairing} \\
\cmidrule(lr){2-3}\cmidrule(lr){4-6}
Budget & SMVP & Rand. & SMVP & Rand. & $\times$ \\
\midrule
25\% & \textbf{1.000} & 1.000 & \textbf{0.786} & 0.051 & 15 \\
10\% & \textbf{0.998} & 0.995 & \textbf{0.936} & 0.020 & 47 \\
5\%  & \textbf{0.988} & 0.932 & \textbf{0.932} & 0.010 & 93 \\
\bottomrule
\end{tabular}
\vspace{-4pt}
\caption{\textbf{Cross-view pairing of SMVP anchors in feature space.} View spread separates only under tight budgets, while pairing exceeds the random baseline by up to $93\times$. An independent geometric check with VGGT is reported in the text.}
\label{tab:corr}
\vspace{-4pt}
\end{table}

\paragraph{Comparison with other pruner families.}
Tab.~\ref{tab:extra} adds Geo3DPruner \cite{li2026geo3dpruner}, which is unreleased and built into a VGGT-trained video 3D LLM; our training-free port lifts tokens to voxels with VGGT-1B and ranks them by its last cross-frame attention. Running VGGT adds 2.60\,s and 5.1\,GB, so its TTFT (3.00\,s) exceeds even the full-token model (1.20\,s), versus 0.46\,s for SMVP; the trained original may score higher, but this cost remains for any general MLLM. Video pruners \cite{shen2025fastvid,shao2025holitom} assume dense, temporally adjacent frames, whereas our views span a whole scan: SMVP outperforms FastVID, which empties 6.6\% of the views, while HoliTom, which merges token clusters rather than selecting tokens, is higher at 10\% but lower at 5\%. On the outdoor Ego3D-Bench \cite{gholami2025ego3d} (5--6 sparsely overlapping surround cameras, 1,000 multiple-choice questions), anchors are supported by 2.0 views instead of 3.6, yet SMVP stays at or above the full-token model, VisPruner, and the per-camera driving pruner Prune2Drive \cite{xiong2026prune2drive}.

\begin{table}[tb]
\centering
\footnotesize
\setlength{\tabcolsep}{5pt}
\begin{tabular}{lcccc}
\toprule
 & \multicolumn{2}{c}{VSI-Bench} & \multicolumn{2}{c}{Ego3D-Bench} \\
\cmidrule(lr){2-3}\cmidrule(lr){4-5}
Method & 10\% & 5\% & 10\% & 5\% \\
\midrule
\textcolor{gray}{Baseline} & \textcolor{gray}{38.5} & \textcolor{gray}{38.5} & \textcolor{gray}{49.2} & \textcolor{gray}{49.2} \\
Geo3DPruner$^\dagger$ & 33.8 & 30.8 & -- & -- \\
FastVID     & 37.1 & 36.1 & -- & -- \\
HoliTom     & \textbf{39.0} & 37.0 & -- & -- \\
VisPruner   & 37.3 & 36.1 & 48.7 & 50.5 \\
Prune2Drive & -- & -- & 50.7 & 50.7 \\
\textbf{SMVP} & 38.5 & \textbf{37.6} & \textbf{50.8} & \textbf{53.0} \\
\bottomrule
\end{tabular}
\vspace{-4pt}
\caption{\textbf{Other pruner families} on VSI-Bench (Avg.) and Ego3D-Bench (Acc.). $^\dagger$Approximate port.}
\label{tab:extra}
\vspace{-4pt}
\end{table}

\section{Conclusion}
We revisit visual token pruning for multi-view spatial understanding and find that per-view criteria overlook cross-view spatial-support tokens and redundancy. SMVP, a training-free, pose-free pruner, addresses both over the joint token pool with anchor, redundancy-aware saliency, and coverage components. On three benchmarks with two MLLMs, it largely preserves the backbone's spatial reasoning under aggressive pruning and compares favorably with existing pruners; its quadratic similarity cost remains a limitation for very many views.

\section{Acknowledgments}
This work was supported by National Science and Technology Major Project (2024ZD01NL00100), The Major Key Project of PCL (PCL2025A03), and Hong Kong RGC GRF 15225023.


\bibliography{aaai2027}


\end{document}